\pdfoutput=1  
\documentclass[11pt]{article}

\usepackage[utf8]{inputenc}
\usepackage[T1]{fontenc}
\usepackage[margin=1in]{geometry}
\usepackage{lmodern}
\usepackage{microtype}
\usepackage{amsmath,amssymb}
\usepackage{graphicx}
\usepackage{booktabs}
\usepackage{longtable}
\usepackage{xcolor}
\usepackage{listings}
\usepackage{tikz}
\usetikzlibrary{positioning,arrows.meta,fit,backgrounds,shadows}
\usepackage{fontawesome5}
\usepackage{placeins}
\usepackage[most]{tcolorbox}
\usepackage{titlesec}
\usepackage{caption}
\usepackage{enumitem}
\usepackage[scaled=0.92]{helvet}
\usepackage[numbers,sort&compress]{natbib}
\usepackage[colorlinks=true,linkcolor=blue!50!black,citecolor=blue!50!black,urlcolor=blue!50!black]{hyperref}
\usepackage[capitalise,noabbrev]{cleveref}
\usepackage[strings]{underscore}

\usepackage{xurl}
\newif\ifdraft \draftfalse
\ifdraft
  \newcommand{\todo}[1]{\textcolor{red}{[TODO: #1]}}
\else
  \newcommand{\todo}[1]{}
\fi



\newcommand{\robo}{\texttt{robo}}
\newcommand{\sys}{ActBridge Agent}

\definecolor{accent}{HTML}{0052CC}      
\definecolor{accentbg}{HTML}{F3F7FE}
\definecolor{codebg}{HTML}{F6F7F9}
\hypersetup{linkcolor=accent,citecolor=accent,urlcolor=accent}
\titleformat{\section}{\sffamily\Large\bfseries\color{accent}}{\thesection}{0.7em}{}
\titleformat{\subsection}{\sffamily\large\bfseries}{\thesubsection}{0.6em}{}
\titleformat{\paragraph}[runin]{\sffamily\bfseries}{}{0pt}{}
\titlespacing*{\section}{0pt}{2.6ex plus .6ex minus .2ex}{1.1ex plus .2ex}
\titlespacing*{\subsection}{0pt}{2.0ex plus .5ex minus .2ex}{0.8ex plus .2ex}
\titlespacing*{\paragraph}{0pt}{1.4ex plus .4ex minus .2ex}{0.8em}
\setlist{topsep=2pt,itemsep=1pt,parsep=2pt}
\renewenvironment{abstract}{\begin{tcolorbox}[enhanced,breakable,colback=accentbg,colframe=accent!35,boxrule=0.5pt,
  arc=3pt,left=10pt,right=10pt,top=7pt,bottom=7pt]
  {\centering\sffamily\bfseries\large\color{accent} Abstract\par}\smallskip\small}{\end{tcolorbox}}

\makeatletter
\renewcommand{\maketitle}{%
  \thispagestyle{plain}
  \noindent\raisebox{-0.5\height}{\includegraphics[height=8.5mm]{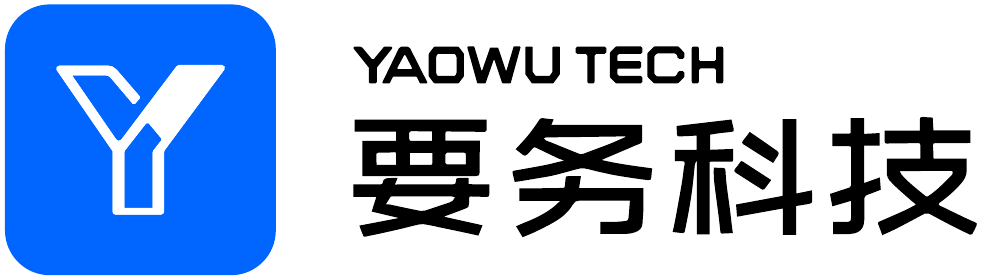}}\hspace{9mm}%
  \raisebox{-0.5\height}{\includegraphics[height=6.2mm]{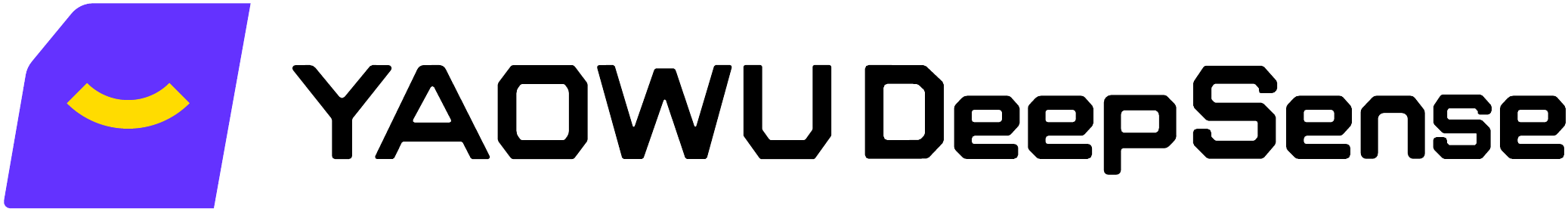}}\par
  \vspace{2.5mm}{\color{black!30}\hrule height 0.5pt}\vspace{6mm}
  {\centering\sffamily\bfseries\LARGE \sys: Task-Agnostic Code-as-Action\\[1mm]for Bimanual Manipulation\par}
  \vspace{4mm}{\color{black!30}\hrule height 0.5pt}\vspace{5mm}
  {\centering\sffamily\large
   \textbf{Honggang Jiang}$^{*}$\quad Wen Tian\quad Zhihao Xu\quad Wenzhuo Xue\\[1mm] Hongru Hua$^{\dagger}$\quad Yanjian Zou$^{\dagger}$\quad Donghai Shi$^{\dagger}$\par\vspace{1.5mm}
   \normalsize Yaowu Tech $\cdot$ DeepSense\par\vspace{1.5mm}
   \small $^{*}$Project lead and core contributor\quad $^{\dagger}$Project supervision\par\vspace{1mm}
   \footnotesize\texttt{\{jianghonggang, tianwen, xuzhihao, xuewenzhuo, huahongru, zouyanjian, shidonghai\}@yaowutech.com}\par}
  \vspace{6mm}}
\makeatother

\begin{document}
\maketitle

\begin{abstract}
Agents in which a large language model (LLM) writes Python against a robot API are the strongest pure-API
entries on the RoboDojo bimanual manipulation benchmark. Much of their reported progress, however, came from
task-specific notes, per-task programs and knowledge of the scoring code. The benchmark's Agent Track Rules of
November 2026 no longer allow these: the only task-dependent input is the official task description, and
nothing may be tuned from rollouts on the benchmark's layouts.
We present \sys, a task-agnostic code-as-action agent built to these rules. The model sees the same text on every task
except that description. It acts through a small API of perception (open-vocabulary segmentation with SAM~3,
back-projection and triangulation from calibrated cameras) and IK-checked motion, while a step bridge lets it
think without spending simulation steps.
In the benchmark committee's own evaluation (50 episodes per task on 34 tasks) it scores \textbf{43.48} with
\texttt{gpt-6.2-sol}, third among the conforming entries on the board of 16 December 2026; our self-test of the same
code on another seed gave 40.97.
We also measure what conformance cost, in two steps. An earlier version with notes and programs on 12 tasks
scored 62.2 in self-evaluation. A version without them scored 63.29, but the committee's review found that
it read the episode's step limit and had been tuned from layout rollouts. Removing both, and re-measuring the motion
constants in a scene of our own, lowered the same-seed score by 22.3 points, with losses on 19 of 34 tasks.
We report the skills we withdrew, the changes that measured negative, and how episodes fail.
Since run-to-run variance is large (a standard deviation of 22.9 points per task--seed unit at two
episodes), development before the review relied on concurrent paired runs. We describe that protocol and
release our development and evaluation logs.
\par\medskip\noindent
{\sffamily\small\textbf{Code:} \url{https://github.com/yaowu-ai/actbridge-robodojo-submission}}
\end{abstract}

\section{Introduction}\label{sec:intro}

A capable LLM can act as a robot policy by writing programs against a perception-and-motion API, an idea
introduced by Code as Policies~\citep{liang2023code} and since grown into full agents that observe, write code,
execute it, and look again. On RoboDojo~\citep{robodojo}, a simulated benchmark of bimanual tasks with two
6-DoF arms and three RGB cameras, such code-as-action agents became the strongest entries that use no
trained policy (e.g.\ PyRUA-Lean~\citep{pyrualean}, EmbodiedEvo~\citep{embodiedevo}).

Much of that progress had a task-specific source: notes describing how to solve a given task, programs
selected by task name, object dimensions copied from scene assets, and thresholds read from the checker.
The Agent Track Rules published by the benchmark on 14 November 2026 draw a line. The only task-dependent
text an agent may receive is the official Detail Description. Code may not be chosen by task, seed, layout or
object identity~\citep{robodojo_rules}. No scoring detail may appear even in general documents. Feedback from
rollouts on the benchmark's layouts may not be used to tune or improve the agent, even pooled over many tasks,
and development and evaluation logs must be published. Under these rules almost every strong entry was marked
as non-conforming.

Our own agent met these rules in two steps, and the second was not voluntary. After 14 November we removed
all per-task material and released version~1.0, which scored 63.29 in our self-evaluation. The committee's
code review of 8 December found that it still did not conform: the agent was told the episode's step limit,
and its thresholds, advice and several skills had been adjusted from runs on the benchmark's layouts. Version~1.3
removes all of this and is the version the committee evaluated. This paper describes that version and uses the
earlier ones to measure what each kind of knowledge was worth.

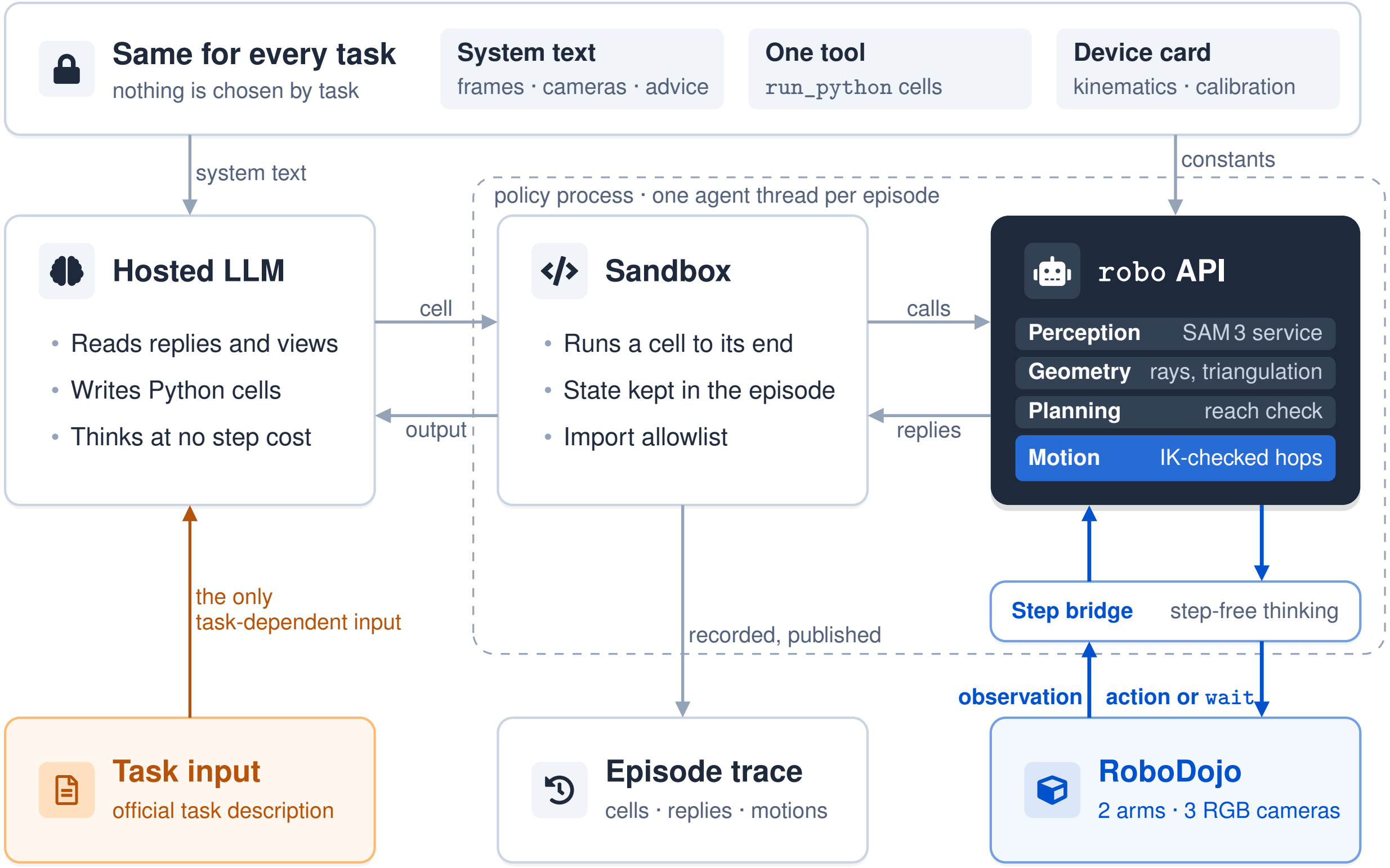
\begin{figure}[!tbp]
  \centering
\definecolor{ovink}{HTML}{1E293B}\definecolor{ovline}{HTML}{CBD5E1}\definecolor{ovchip}{HTML}{F1F5F9}
\definecolor{ovmute}{HTML}{52607A}\definecolor{ovflow}{HTML}{94A3B8}\definecolor{ovdark}{HTML}{1E293B}
\definecolor{ovdchip}{HTML}{334155}\definecolor{ovamber}{HTML}{B45309}\definecolor{ovamberbg}{HTML}{FFF7ED}
\definecolor{ovamberln}{HTML}{FDBA74}
\begin{tikzpicture}[x=.965cm, y=1cm, font=\sffamily, >={Triangle[length=1.9mm, width=1.7mm]},
    card/.style={draw=ovline, line width=.8pt, rounded corners=5pt, fill=white,
                 drop shadow={opacity=.09, shadow xshift=0pt, shadow yshift=-1.3pt}},
    chip/.style={fill=ovchip, rounded corners=3pt},
    ttl/.style={anchor=base west, font=\sffamily\bfseries\normalsize, text=ovink, inner sep=0},
    sub/.style={anchor=base west, font=\sffamily\scriptsize, text=ovmute, inner sep=0},
    bul/.style={anchor=base west, font=\sffamily\footnotesize, text=ovink, inner sep=0},
    ico/.style={fill=ovchip, rounded corners=3pt, minimum size=6.6mm, inner sep=0, text=ovink, font=\small},
    flow/.style={->, draw=ovflow, line width=1pt, rounded corners=4pt},
    lab/.style={font=\sffamily\scriptsize, text=ovmute, inner sep=1.5pt}]
  \newcommand{\ovb}{\textcolor{ovflow}{\textbullet}\hspace{.45em}}

  \begin{scope}[yshift=1cm]
  \path[card] (0,7.55) rectangle (16.5,9.1);
  \node[ico] at (.75,8.325) {\faLock};
  \node[ttl] at (1.3,8.38) {Same for every task};
  \node[sub] at (1.3,7.98) {nothing is chosen by task};
  \foreach \x/\t/\s in {5.3/System text/{frames · cameras · advice},
                        9.05/One tool/{\texttt{run\_python} cells},
                        12.8/Device card/{kinematics · calibration}} {
    \path[chip] (\x,7.85) rectangle ++(3.45,.95);
    \node[anchor=base west, font=\sffamily\bfseries\footnotesize, text=ovink, inner sep=0] at (\x+.2,8.42) {\t};
    \node[sub] at (\x+.2,8.03) {\s};
  }

  \path[card] (0,3.2) rectangle (4.5,6.6);
  \node[ico] at (.75,5.95) {\faBrain};
  \node[ttl] at (1.3,5.83) {Hosted LLM};
  \node[bul] at (.55,5.0) {\ovb Reads replies and views};
  \node[bul] at (.55,4.45) {\ovb Writes Python cells};
  \node[bul] at (.55,3.9) {\ovb Thinks at no step cost};

  \path[card] (6,3.2) rectangle (10.5,6.6);
  \node[ico] at (6.75,5.95) {\faCode};
  \node[ttl] at (7.3,5.83) {Sandbox};
  \node[bul] at (6.55,5.0) {\ovb Runs a cell to its end};
  \node[bul] at (6.55,4.45) {\ovb State kept in the episode};
  \node[bul] at (6.55,3.9) {\ovb Import allowlist};

  \path[rounded corners=6pt, fill=ovdark, drop shadow={opacity=.25, shadow xshift=0pt, shadow yshift=-2pt}]
    (12,3.2) rectangle (16.5,6.6);
  \node[ico, fill=ovdchip, text=white] at (12.75,5.95) {\faRobot};
  \node[ttl, text=white] at (13.3,5.83) {\texttt{robo} API};
  \foreach \y/\t/\s in {5.02/Perception/{SAM\,3 service}, 4.56/Geometry/{rays, triangulation},
                        4.10/Planning/{reach check}} {
    \path[fill=ovdchip, rounded corners=2.5pt] (12.3,\y) rectangle ++(3.9,.38);
    \node[anchor=base west, font=\sffamily\bfseries\scriptsize, text=white, inner sep=0] at (12.45,\y+.12) {\t};
    \node[anchor=base east, font=\sffamily\scriptsize, text=ovline, inner sep=0] at (16.05,\y+.12) {\s};
  }
  \path[fill=accent!85!white, rounded corners=2.5pt] (12.3,3.48) rectangle ++(3.9,.54);
  \node[anchor=base west, font=\sffamily\bfseries\scriptsize, text=white, inner sep=0] at (12.45,3.67) {Motion};
  \node[anchor=base east, font=\sffamily\scriptsize, text=white, inner sep=0] at (16.05,3.67) {IK-checked hops};

  \end{scope}

  \path[card, draw=ovamberln, fill=ovamberbg] (0,0) rectangle (4.5,1.7);
  \node[ico, fill=ovamberln!45, text=ovamber] at (.75,.85) {\faFile*[regular]};
  \node[ttl, text=ovamber] at (1.3,.95) {Task input};
  \node[sub, text=ovamber] at (1.3,.52) {official task description};

  \path[card] (6,0) rectangle (10.5,1.7);
  \node[ico] at (6.75,.85) {\faHistory};
  \node[ttl] at (7.3,.95) {Episode trace};
  \node[sub] at (7.3,.52) {cells · replies · motions};

  \path[card, draw=accent!55, fill=accentbg] (12,0) rectangle (16.5,1.7);
  \node[ico, fill=accent!14, text=accent] at (12.75,.85) {\faCube};
  \node[ttl, text=accent] at (13.3,.95) {RoboDojo};
  \node[sub, text=accent] at (13.3,.52) {2 arms · 3 RGB cameras};

  \path[card, draw=accent!55] (12,2.6) rectangle (16.5,3.3);
  \node[anchor=base west, font=\sffamily\bfseries\scriptsize, text=accent, inner sep=0] at (12.25,2.87) {Step bridge};
  \node[anchor=base east, font=\sffamily\scriptsize, text=ovmute, inner sep=0] at (16.25,2.87) {step-free thinking};

  \draw[draw=ovflow, dashed, line width=.6pt, rounded corners=7pt] (5.7,2.45) rectangle (16.8,8.05);
  \node[anchor=base west, font=\sffamily\scriptsize, text=ovmute, inner sep=0] at (5.95,7.75)
    {policy process · one agent thread per episode};

  \draw[flow] (2.25,8.55) -- node[lab, right] {system text} (2.25,7.6);
  \draw[flow] (14.25,8.55) -- node[lab, right, pos=.3] {constants} (14.25,7.6);
  \draw[flow] (4.5,6.35) -- node[lab, above] {cell} (6,6.35);
  \draw[flow] (6,5.25) -- node[lab, below] {output} (4.5,5.25);
  \draw[flow] (10.5,6.35) -- node[lab, above] {calls} (12,6.35);
  \draw[flow] (12,5.25) -- node[lab, below] {replies} (10.5,5.25);
  \draw[flow, draw=ovamber] (2.25,1.7) -- node[lab, right, text=ovamber, align=left] {the only\\[-1pt]task-dependent input} (2.25,4.2);
  \draw[flow] (8.25,4.2) -- node[lab, right, pos=.62] {recorded, published} (8.25,1.7);
  \draw[flow, draw=accent, line width=1.3pt] (13.2,3.3) -- (13.2,4.2);
  \draw[flow, draw=accent, line width=1.3pt] (15.3,4.2) -- (15.3,3.3);
  \draw[flow, draw=accent, line width=1.3pt] (13.2,1.7) -- node[lab, left, pos=.28, text=accent, font=\sffamily\bfseries\scriptsize] {observation} (13.2,2.6);
  \draw[flow, draw=accent, line width=1.3pt] (15.3,2.6) -- node[lab, left, pos=.72, text=accent, font=\sffamily\bfseries\scriptsize] {action or \texttt{wait}} (15.3,1.7);
\end{tikzpicture}
  \caption{Architecture of \sys. A hosted language model writes Python cells; a sandbox runs them against
  \robo{}, a small API of perception (masks from a local SAM~3 service), geometry, reach planning and
  IK-checked motion. A cell's \robo{} calls block until the robot has done what was asked. The step bridge
  hands the resulting joint actions to the benchmark one control step at a time and answers \texttt{wait}
  while the model thinks, so the simulator advances only when there is an action to execute. The system text,
  the tool and the device card are the same for every task; the instruction with its official description is
  the only task-dependent input. Every cell, reply and motion is recorded and published.}
  \label{fig:overview}
\end{figure}

This paper asks two questions. How far does a code-as-action agent get when it is held to these rules? And
what did the two kinds of knowledge that the rules exclude, task-specific material and tuning from layout
rollouts, contribute to an otherwise similar agent?

Our answer to the first is a deliberately small agent (\cref{sec:method}). One code-execution tool runs
Python cells against a \robo{} API of about fifteen calls. The model's system text is identical for every task
except the official description, and a unit test enforces this. Execution runs in joint space through an
IK-checked driver, and a step bridge keeps simulation time still while the model thinks. Device constants are
computed from the benchmark's robot files, and the motion constants are measured in a scene that contains no
benchmark task, layout or object. With \texttt{gpt-6.2-sol} the agent scores 43.48 on the Agent board's four
dimensions in the committee's evaluation, third among the conforming entries on the board of 16 December
2026, the day the result was listed, and 40.97 in our self-test on
another seed (\cref{sec:exp-main}). The second question has a two-part answer: per-task knowledge was worth
about 12 points on the tasks that had it, and what the review removed about 22 points across the board
(\cref{sec:exp-conf,sec:exp-review}). \Cref{fig:overview} gives the overview.

\paragraph{Contributions.}
\begin{itemize}
  \item A task-agnostic code-as-action agent for bimanual manipulation whose text, tools and constants owe
        nothing to rollouts on the benchmark's layouts, with a test that enforces that only the official
        description depends on the task, and its officially evaluated results on all 34 scored tasks
        (\cref{sec:method,sec:exp-main}).
  \item Two paired per-task estimates on the same seed with 50 episodes per task: what task-specific knowledge
        was worth, and what the step limit and rollout-derived tuning were worth
        (\cref{sec:exp-conf,sec:exp-review}), with an account of general-looking skills we withdrew
        (\cref{sec:exp-withdrawn}).
  \item A way to set motion constants without the benchmark: a calibration scene of primitive shapes and
        scripted motions, with decision rules written before the run (\cref{sec:calibration}).
  \item A record of how the earlier versions were measured under noise: concurrent A/B arms, same-code
        (A/A) repeats, process metrics from traces, and a failed automated self-improvement loop as a
        cautionary case (\cref{sec:methodology}).
  \item An analysis of 1{,}700 episodes of version~1.0 from their traces, a base-model comparison and a
        catalogue of negative results (\cref{sec:exp-failures,sec:exp-models,sec:exp-negative}).
        Development and evaluation logs are released (\cref{sec:release}).
\end{itemize}

\section{Related Work}\label{sec:related}

\paragraph{LLMs as robot policies.} SayCan~\citep{ahn2022saycan} grounds LLM plans in learned affordances and
Inner Monologue~\citep{huang2022innermonologue} feeds perception back into the plan.
Code as Policies~\citep{liang2023code} and ProgPrompt~\citep{singh2023progprompt} have the model write
programs against perception and control primitives; VoxPoser~\citep{huang2023voxposer} and
ReKep~\citep{huang2024rekep} have it write spatial objectives for an optimiser instead. These systems generate a
program or a plan once, or once per stage. The agents considered here work in a ReAct-style
loop~\citep{yao2023react} with executable code as the action format~\citep{wang2024codeact}: the model writes a
cell, sees what the device did, and writes the next one, for hundreds of turns per episode.
The alternative to an API-driven agent is a trained vision-language-action model such as
RT-2~\citep{rt2}, OpenVLA~\citep{kim2024openvla} or $\pi_0$~\citep{black2024pi0}, often trained on bimanual
teleoperation data~\citep{zhao2023aloha}. RoboDojo ranks both kinds; this paper is about the first.

\paragraph{Agents on RoboDojo.} PyRUA-Lean~\citep{pyrualean} established code-as-action with joint-space
actions and SAM~3 perception on this benchmark. Our runtime is an independent implementation of that idea and
copies none of its code or text. EmbodiedEvo~\citep{embodiedevo} and Embodied Turing
Machines~\citep{etm} add task-scoped experience and programs, and HexaShell~\citep{hexashell} is a harness for robot coding agents from which one of our earlier versions
adapted per-task programs. The current rules exclude
all three kinds of task-scoped material. Concurrent agents evaluated on the benchmark include
SOLVE~\citep{solve} and Auriga~\citep{auriga}. We do not compare designs with them, because we have not run them ourselves;
\cref{tab:main} lists the committee's results.

\paragraph{Skill libraries and self-improvement.} Voyager~\citep{wang2023voyager} grows a library of code
skills by exploration and Eureka~\citep{ma2024eureka} has an LLM iterate on reward code.
R$^2$SI~\citep{r2si} and EmbodiedEvo revise per-task skill documents behind a gate.
We report an automated self-improvement loop over our own code that promoted nothing
(\cref{sec:methodology}). We also report that skills which look general can still carry task knowledge,
depending on how they were developed (\cref{sec:exp-withdrawn}).

\paragraph{Perception and motion.} We use SAM~3~\citep{sam3} for open-vocabulary masks. The benchmark builds
on Isaac Lab~\citep{isaaclab} and cuRobo~\citep{curobo} and runs policies through
XPolicyLab~\citep{xpolicylab}. Related bimanual and tabletop benchmarks include RoboTwin~2.0~\citep{chen2025robotwin2},
RLBench~\citep{james2020rlbench} and LIBERO~\citep{liu2023libero}.

\paragraph{Evaluation methodology.} \citet{henderson2018deep}, \citet{colas2018seeds} and
\citet{agarwal2021deep} show how few-run evaluations mislead in deep RL. \citet{miller2024errorbars} argues
for standard errors and paired differences in language-model evaluations, and \citet{kapoor2024agents} for
cost-controlled, holdout-aware agent benchmarks. Concurrent control arms and A/A tests are standard practice in
online experimentation~\citep{kohavi2020trustworthy}. Our setting combines the difficulties: an expensive,
stochastic model in the loop, all-or-nothing task scores, and shared cloud infrastructure that changes under a
running experiment. We apply paired concurrent designs and report the noise they have to overcome.

\section{Benchmark and Rules}\label{sec:setting}

\paragraph{RoboDojo.} Two ARX X5 arms with parallel grippers face a table. The cameras are one fixed head
camera and one camera on each wrist, all RGB at $640\times480$. The 42 tasks are grouped
into five dimensions: Generalization (12 tasks, each with a standard and a \texttt{\_random} configuration of
25 episodes each), Precision (8), Long-Horizon (8), Memory (6) and Open (8). Every task has a step budget,
between 300 and 1{,}900 control steps on the 34 scored tasks. A task either scores all-or-nothing or gives
latched partial credit for reached sub-goals. Some tasks also fail an episode when a constraint is violated
too often. Public evaluation layouts exist for seeds 0--2.

\paragraph{Agent Track Rules.} The Agent board ranks by the mean of the Generalization, Precision,
Long-Horizon and Memory scores; Open is reported but not counted. The rules~\citep{robodojo_rules}:
(i) the official Detail Description is the only task-dependent text;
(ii) no notes, hints, examples, workflows or experience per task;
(iii) no scoring details (thresholds, tolerances, trigger logic) beyond the description, even in general documents;
(iv) no code chosen by task name, seed, layout or object identity; a single-task workflow wrapped as a
     ``skill'' does not conform;
(v) general skill libraries, harnesses, camera calibration and closed-loop behaviour within an episode are allowed;
(vi) rewards, scores, failures and trajectories of rollouts on the benchmark's layouts may not be used to tune
     parameters, select models or versions, or improve prompts, tools or skills, also when pooled over many tasks;
     the agent may not read the episode's step limit; development and evaluation logs must be published.
An Agent entry is evaluated on one seed, and the committee runs the submitted code itself, on a seed for
which no layouts are public (seed~3 in our case). Entries found not to conform are listed with a star and
the provisions they deviate from. On 15 November 2026 the only unstarred entries were WorldScape-R$^2$SI and the official
GPT-6-Astra baseline; every strong agent was starred. Entries queued before the rules were still evaluated,
with stars, and WorldScape-R$^2$SI has since been starred as well. On 16 December 2026 the board listed four
agent entries without a star: HERON-WorldRUA, SOLVE-Base, ours and the baseline.

\paragraph{The review of our submission.} We gave the committee the code of version~1.0 on 6 December. The committee's code review
of 8 December found two deviations from rule~(vi). First, the agent read the episode's step limit: the limit
was shown after every cell, the notes told the model that steps were its budget, and giving up was gated on
the share of steps left. Second, thresholds, motion parameters, reply hints, several skills and the advice in
the operating notes had been adjusted from runs and failures on the public layouts. We had read the rule as
excluding tuning on single tasks and had pooled every comparison over many tasks; the committee ruled that
pooling makes no exception. Versions~1.1 to~1.3 remove both (\cref{sec:exp-review}). Version~1.3 is the one
the committee evaluated and listed as conforming.

\paragraph{Interface.} The agent receives RGB images and proprioception only, with no depth and no layout or
object metadata. It runs as a remote policy server, and the benchmark's client exchanges observations and
joint-space actions with it over WebSocket. The Detail Description is read from the observation
(\texttt{extra\_info.detailed\_instruction}), and a run without it stops instead of falling back to a local copy.

\section{The Agent}\label{sec:method}

\sys{} has four parts (\cref{fig:overview}): a tool loop around the LLM, a sandbox that executes the model's cells,
the \robo{} API, and a bridge that turns blocking API calls into the benchmark's step-by-step protocol.
The agent runtime is about 1{,}200 lines of Python; the released package, with the device layer underneath it
(device card, kinematics, motion primitives, perception), has about 3{,}500 lines without tests. This section
describes version~1.3, the version the committee evaluated; \cref{sec:exp-review} lists what earlier versions
had in addition.

\subsection{Code-as-action loop}
Each episode starts one agent thread. The model receives a system text and one tool, \texttt{run\_python}, and
calls it repeatedly with Python cells. The system text consists of the general operating notes
(\cref{sec:knowledge}), the episode's instruction and the official Detail Description. A cell runs to completion
before its output is returned. The output contains printed text, the replies of the motion calls inside the
cell, and any images the cell attached with \robo{}\texttt{.show}. Images older than the latest three are
replaced by a short note, which bounds context growth over episodes of several hundred turns.
The sandbox allows only computation modules (\texttt{math}, \texttt{numpy} and a few standard ones) and refuses
dunder access and builtins that reach the file system or the interpreter. A cell that computes for 600\,s
without moving the device is stopped, and the model is told why.
The episode ends when the benchmark ends it, on success or when its step budget runs out. The agent is not
told that budget or how many steps it has taken. \robo{}\texttt{.give\_up} is for impossible tasks.

\Cref{fig:trace} shows two cells of one episode. The pattern is typical: the model first measures, then
writes a whole sub-task as one cell whose branches check each motion's reply before the next motion starts.
The episode shown is from version~1.0, whose replies carried fields that version~1.3 no longer has (the step
count, \texttt{hold\_note}).

\begin{figure}[!tbp]
\begin{lstlisting}[basicstyle=\ttfamily\scriptsize]
# cell 1 (0 steps): read the task, look, measure the three blocks from pixels picked in the head view
print(robo.task); print(robo.state()); robo.show('cam_head', crop=(208,391,290,480))
for k,p in {'p':(233,412),'y':(225,437),'d':(270,461)}.items():
    print(k, robo.locate(point=p))
>>> Stack the three blocks with different textures.
>>> p {'found': True, 'center_xyz': [0.1923, -0.102, 0.7936], 'top_z': 0.7936, 'length_m': 0.048,
       'width_m': 0.0364, 'method': 'visual hull', 'views': ['cam_head', 'cam_right_wrist'], ...}

# cell 5 (39 steps): pick the yellow block and set it on the base, checking every reply
pick = mv(at(yell, .772))
if pick['ok'] or pick['tip'][2] < .779:
    c = grip(0)
    if c['holding']:
        lift = mv(at(yell, .889))
        if lift['holding'] and not lift.get('hold_note'):
            above = mv(at(base, .904))
            if above['ok'] and above['holding']:
                place = mv(at(base, .807))
                if place['tip'][2] < .823:
                    grip(1); mv(at(base, .905))
robo.show(H, crop=(201,390,293,478)); robo.show(W)
>>> {'ok': True, 'tip': [0.2518, -0.0732, 0.773], 'error_m': 0.0011, 'pitch': 89.88, 'yaw': 84.75, ...}
\end{lstlisting}
\caption{Two of the eight cells of a successful stack\_blocks episode of the version~1.0 run (108 of 550 steps),
abridged. \texttt{mv}, \texttt{grip} and \texttt{at} are helpers the model defined in an earlier cell around
\robo{}\texttt{.move\_to} and \robo{}\texttt{.set\_gripper}; \texttt{>>>} marks output returned to the model.}
\label{fig:trace}
\end{figure}

\subsection{Step bridge and joint-space driver}
The benchmark's client calls \texttt{get\_action} once per control step and expects an action. The model's
thread, in contrast, calls blocking functions such as ``move there and report what happened''. A
\emph{StepBridge} connects the two. When a \robo{} call has actions, the bridge hands them out one step at a time
and returns the resulting observation to the blocked call. While the model is thinking, \texttt{get\_action}
answers \texttt{wait} after at most 20\,s, and the client asks again without stepping the simulation. Model
latency therefore costs wall-clock time but no steps.
The \emph{Driver} executes every motion as joint-space actions. Before moving, it checks with IK that every hop
of the path is reachable, so an unreachable target is refused before it costs a step. A move is a straight
line of the fingertips, interpolated at no more than 1\,cm and 20 degrees per control step.

\subsection{The \robo{} API}
\begin{description}
  \item[Scene.] \texttt{task}, \texttt{state()} (per arm: fingertip position, wrist pitch/yaw/roll, gripper
    reading and command, \texttt{holding}), \texttt{show(cameras, crop=, frame=)},
    \texttt{image(camera, start=, frame=)} and \texttt{history()}, which lists the head-camera frames kept
    after every move.
  \item[Perception.] \texttt{locate(prompt | point)} segments a noun phrase or a clicked pixel with SAM~3 in
    every camera that sees it and measures the object from the masks (\cref{sec:perception}).
    \texttt{segment}, \texttt{back\_project} (pixel ray to a horizontal plane), \texttt{triangulate},
    \texttt{project} and \texttt{camera\_info} expose the geometry for the model's own computation.
  \item[Motion.] \texttt{move\_to(arm, tip, pitch, yaw, roll, gripper)} places the fingertips (angles left out
    keep their value). \texttt{can\_reach} answers whether a pose is reachable without moving.
    \texttt{set\_gripper}, \texttt{home} and \texttt{wait} complete the set. Every reply reports where the arm
    actually ended up, and \texttt{holding} is the gripper reading alone.
\end{description}
All positions refer to the fingertips, 0.1576\,m beyond the wrist flange. This length, the table height, the
camera intrinsics and mounts and the joint limits are computed from the benchmark's robot description (URDF and
finger mesh) and its robot, camera and scene configuration files by a script that needs no simulator.

\subsection{Perception without metadata}\label{sec:perception}
Object positions come from the cameras alone. With masks from two or more calibrated views, \texttt{locate}
intersects their back-projected cones and takes the top of the visual hull. In our measurements this gives
height and centre to about 1\,cm, while the footprint can be up to about 2\,cm too large. With one view it
assumes a footprint as deep as it is wide. When the top height is already known, the centre is measured on that plane from one view. SAM~3 runs as a local
HTTP service that a whole batch shares.

\texttt{triangulate} returns how far apart the two rays pass and the angle between them, and \texttt{locate}
returns which views and which method it used; what to make of these is left to the model.

\subsection{Motion constants from a calibration scene}\label{sec:calibration}
A few constants of the motion layer cannot be read from files: when a closed gripper counts as holding, how
long a gripper command is held, how far an arm may move and turn per control step, and when a move counts as
arrived. Up to version~1.2 they were set by hand during development on the benchmark. For version~1.3 we
measured them in a scene of our own, after the committee had answered that this conforms in principle. The
scene is the workcell alone (arms, table and cameras from the benchmark's configuration) with 36 primitive
shapes, cuboids and cylinders in a fixed grid of sizes and friction. It loads no task, layout, task asset or
checker; the motions are scripted and no language model takes part. The rule that turns each measurement into
a value was written down before the scene ran, for example ``the largest hop whose 99th-percentile tracking
error stays under 1\,cm''. One run produced 13{,}140 records (10{,}000 moves, 2{,}720 closes and grasps, 220
descents, 200 homings). \Cref{tab:calibration} gives the outcome.

\begin{table}[!tbp]
  \centering\small
  \begin{tabular}{lcc}
    \toprule
    Constant & Set by hand (v1.2) & Measured (v1.3) \\
    \midrule
    Reading above which a closed gripper counts as holding & 0.03 & 0.0736 \\
    Steps a gripper command is held & 6 & 9 \\
    Hop length, turn per control step & 0.03\,m, 10$^\circ$ & 0.01\,m, 20$^\circ$ \\
    Reached tolerance & 0.015\,m & 0.01\,m \\
    Table clearance & 0.005\,m & 0 \\
    Settle steps at home & 5 & 0 \\
    \bottomrule
  \end{tabular}
  \caption{Motion constants measured in the calibration scene. The joint-home step and the IK solver's settings
  are still set by hand.}
  \label{tab:calibration}
\end{table}

Three of the rules gave no usable value as written, and we amended them after seeing the data: turn limits are
compared at the hop length chosen, moves that never started are left out of the tolerance, and only closes
that actually gripped the object count as readings on an object. The release states each rule as written, why
it failed and both outcomes. The same protocol asked whether three behaviours removed after the review (extra
steps at a goal, shorter hops while holding, a hold check from the wrist camera) should return; by its rules
none did.

\subsection{General operating notes}\label{sec:knowledge}
The model also receives a fixed text of about 900 words. It describes frames and units, the cameras, and
what each call does and returns. Device constants (fingertip offset, table height, the gripper reading that
means ``holding'', the hop length) are filled in from the device card. The text gives no advice on how to
manipulate and names no object, task or checker threshold; it does not mention steps. Up to version~1.1 it was
about 2{,}300 words, most of them manipulation practice learned from runs on the benchmark, which the review
excluded. \cref{app:prompt} reproduces the current text.

\subsection{Enforcing conformance}\label{sec:conformance}
A unit test renders the system text for every task with the description switched off and asserts that the
results are identical. It also checks that the operating notes and every \robo{} help text contain none of a
list of words traceable to individual tasks. Before submission we removed every component tied to a task
name: per-task notes, per-task programs, debugging scripts and the earlier harnesses, together with their
tests. We also removed the skills whose development history tied them to one or two evaluation tasks
(\cref{sec:exp-withdrawn}). After the review, everything whose value or existence came from rollouts on the
benchmark's layouts went as well (\cref{sec:exp-review}). The test cannot check that: where a constant came
from is recorded in the device card's \texttt{sources} section and in the release notes.

\subsection{Robustness}
The model gateway sometimes refused requests outright (HTTP 400) and kept refusing the same context. After
three refusals in a row the agent sends less, dropping old images first and then history. Exceptions inside a
cell are returned to the model as text. These safeguards concern the model service, not manipulation; they
were added after such failures in our runs and are disclosed as such.

\section{Developing Under Noise}\label{sec:methodology}

This section records how the versions up to v1.0 were developed: by measuring changes in rollouts on the
benchmark's public layouts. The committee's review ruled that rule~(vi) excludes this for a submission, pooled
over tasks or not, and v1.3 keeps nothing that was chosen this way. We report the protocol because it is the
history of this agent, because the noise it had to deal with is a property of the benchmark that any reader of
its scores should know, and because it applies unchanged wherever development rollouts are allowed.

\begin{figure}[!tbp]
  \centering
  \includegraphics[width=\linewidth]{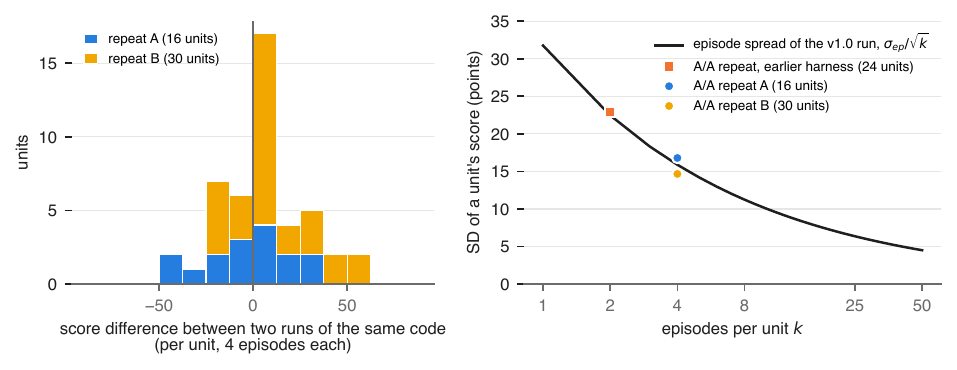}
  \caption{Noise of one unit's score. Left: per-unit score differences between two runs of the same code on
  the same units, four episodes each (repeat A: identical commits on different days; repeat B: commits that
  differ only in an unused model client). Right: the standard deviation of a unit's score against the number
  of episodes. The curve is the spread between episodes of the same unit in the v1.0 run (pooled over its 46
  units) divided by $\sqrt{k}$; the points are independent A/A estimates and fall on it.}
  \label{fig:noise}
\end{figure}

\paragraph{How noisy is a unit?} We call one task configuration on one seed a \emph{unit}. When the same code
runs twice on the same units (an A/A repeat), a unit's score has a standard deviation of 22.9 points at two
episodes per unit and of 15 to 17 at four (\cref{fig:noise}). Single-unit swings of 50 points with identical
code are routine; pour\_balls\_into\_vase, for example, scored 50 and 0 on consecutive days. The source is the
episode itself. Many tasks score all-or-nothing, and across the v1.0 run the scores of two episodes of the same
unit differ with a standard deviation of 32 points. Averaging $k$ episodes divides this by $\sqrt{k}$, which
reproduces the A/A estimates (22.5 at $k=2$, 15.9 at $k=4$) and gives 4.5 points for a 50-episode task. A
development signal of a few points per unit is therefore invisible in a single small run: detecting a
5-point change at $\pm2$\,SE with four episodes per unit takes about 80 paired units.

\paragraph{Protocol.} Each change up to v1.0 was measured as follows.
\begin{enumerate}
  \item \emph{Concurrent arms.} The old and new code run at the same time on separate GPU pods, on the same units
        and seeds. Each arm imports its own code snapshot, so no arm reads code that is being synchronised
        for another.
  \item \emph{Paired differences.} We report the mean per-unit difference $\pm 2$\,SE, with the SE estimated from
        A/A noise and episode counts.
  \item \emph{No stored references.} Units selected because they scored low regress toward the mean when rerun.
        Rerunning identical code on such targets gained $+8.7\pm12.8$ per unit, against $-0.8\pm12.2$ on canaries (\cref{fig:forest}). A candidate is therefore never
        compared with stored scores.
  \item \emph{Process metrics.} Next to scores we read rates from the execution traces: closes that held, lifts
        that kept the object, refused or blocked moves, steps per action, and how episodes ended. A process gain
        pooled across tasks can still reverse on one task, so these metrics inform decisions but do not
        replace scores.
  \item \emph{Breadth.} A change is measured on many tasks at once and kept only if it holds across them. We
        took this to satisfy rule~(vi); the review ruled that it does not.
\end{enumerate}

\begin{figure}[!tbp]
  \centering
  \includegraphics[width=\linewidth]{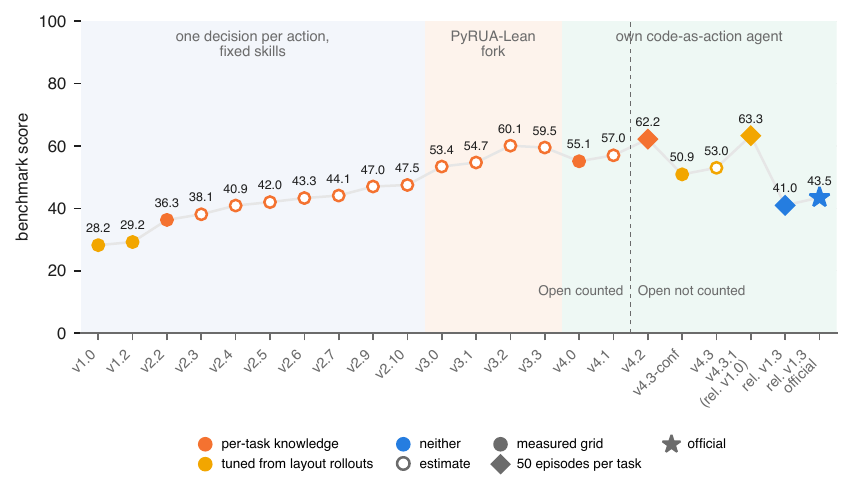}
  \caption{Score of each version of our agent as recorded at its release. Version numbers are internal
  ones; internal 4.3.1 was released as v1.0, and ``rel.\ v1.3'' is the evaluated release (the v1.0 at the far
  left is the first internal harness). Colour: whether the version used per-task knowledge, had none but was
  developed from rollouts on the benchmark's layouts, or neither. Hollow markers are estimates that splice
  re-measured tasks into an earlier full grid; filled circles are measured grids (two or four episodes per
  unit); diamonds are our runs at the native 50 episodes per task, and the star is the committee's. Left of the dashed line the Open dimension is
  counted in the score, right of it not.}
  \label{fig:versions}
\end{figure}

\paragraph{Development trajectory.} \Cref{fig:versions} places the evaluated agent in its development
history. Three designs followed one another: a planner that chose one skill per decision, a fork of
PyRUA-Lean, and our own code-as-action runtime. Most of the rise before the rules came from per-task
knowledge (orange). The first measurement of the same runtime without it dropped by about 11 points, and v1.0 regained that
through general changes and a stronger model. Those general changes were tuned from layout rollouts (yellow);
without them and without the step limit, v1.3 scores 41.0 in our run and 43.5 in the committee's.
The scores in the figure were measured in different ways and are comparable only roughly; the paired
experiments of \cref{fig:forest} are the evidence for individual changes.

\paragraph{A cautionary case: automated self-improvement.} Before this protocol we ran an automated
recursive self-improvement (RSI) loop over our earlier harness. It had five stages: a proposer LLM edits a copy
of the code, a static gate checks the edit and runs the tests, a critic reviews the diff, the target task and
canary tasks are probed at two episodes per unit, and a statistical gate decides. It tried more than 20
candidates, promoted none and cost about \$630. The gate compared candidates with the champion's
\emph{stored} scores, which were selected to be lucky. On play\_Xylophone, for instance, the champion's dev
score was 50, its held-out score 0, and every retest 0. As a result every canary change looked negative.
The loop failed because of how it measured, not because the proposer had no ideas. This experience led to
the concurrent paired design above.

\paragraph{Infrastructure confounds.} Three infrastructure problems would have shown up as policy effects
had we not caught them.
\begin{itemize}
  \item One NVIDIA driver branch (595.x) crashed Isaac Sim's renderer on most cloud hosts. A Vulkan profile that
        caps one reported device property avoids the crash on RTX 4090s (\cref{app:infra}).
  \item Hosts rebooted under running batches, and the shared network volume once stalled for about 70 minutes.
  \item In the benchmark itself, articulated parts did not return to their rest pose between episodes until
        upstream commit 09bd5f5. This made two button tasks unscorable whatever the policy did.
\end{itemize}
Units affected by any of these are excluded or re-run, and every aggregation drops units with fewer episodes
than planned.

\section{Experiments}\label{sec:experiments}

\paragraph{Versions and runs.} Three versions appear in this section. \emph{v4.2} (an internal number) used
per-task notes and programs. \emph{v1.0} is the first release without any per-task material; the review found
that it read the step limit and had been tuned from layout rollouts (\cref{sec:setting}). \emph{v1.3} is the
release the committee evaluated, and what \cref{sec:method} describes. All three use the same runtime design
and, except v4.2 (\texttt{gpt-6.1-sol}), the same model, \texttt{gpt-6.2-sol} at reasoning effort high.

Every run reported with 50 episodes per task uses the native episode count (25+25 for the standard and
\texttt{\_random} configurations of Generalization tasks) and is scored by RoboDojo's own \texttt{summarize}.
The official run is the committee's, on seed~3. Our own runs of v4.2, v1.0 and v1.3 are on seed~0, on RTX~4090
cloud pods with one evaluation unit and one SAM~3 service per GPU. The self-test of v1.3 was run once, after
the version was frozen, as the committee recommended; nothing was changed from it. Development A/Bs of the
versions up to v1.0 used seed~0 (and seed~1 where stated) with four episodes per unit.

\subsection{Main result}\label{sec:exp-main}

\begin{table}[!tbp]
  \centering\small
  \begin{tabular}{llccccc}
    \toprule
    Entry & Conforming & Gen & Prec & LH & Mem & Agent score \\
    \midrule
    \multicolumn{7}{l}{\emph{Official board, 16 Dec 2026, evaluated by the committee}} \\
    \quad HexaShell                     & no$^\star$ & 83.7 & 86.4 & 89.7 & 99.3 & 89.8 \\
    \quad HyperBrain-RSI                & no$^\star$ & 84.8 & 85.2 & 90.6 & 98.2 & 89.7 \\
    \quad HERON-WorldRUA                & yes & 77.1 & 81.2 & 87.2 & 98.0 & 85.9 \\
    \quad Mibot-RUA                     & no$^\star$ & 75.1 & 76.4 & 87.1 & 97.2 & 83.9 \\
    \quad SOLVE-Base                    & yes & 68.9 & 64.7 & 72.6 & 93.0 & 74.8 \\
    \quad \textbf{\sys{} (v1.3)}        & yes & 31.5 & 28.2 & 41.2 & 73.0 & \textbf{43.48} \\
    \quad GPT-6-Astra baseline          & yes & 33.4 & 12.7 & 21.5 & 43.0 & 27.6 \\
    \midrule
    \multicolumn{7}{l}{\emph{Our self-evaluations, seed 0, 50 episodes per task}} \\
    \quad v4.2: notes + programs (\texttt{gpt-6.1-sol})   & no  & 40.3 & 51.0 & 63.0 & 94.4 & 62.2 \\
    \quad v1.0: step limit, rollout-tuned    & no  & 49.6 & 49.5 & 63.6 & 90.4 & 63.29 \\
    \quad \sys{} (v1.3)                      & yes & 31.7 & 24.3 & 38.5 & 69.3 & 40.97 \\
    \bottomrule
  \end{tabular}
  \caption{Agent-board scores (mean of four dimensions; Open not counted). Official entries are as listed on
  16 Dec 2026; the board stars ($\star$) entries that deviate from the Agent Track Rules, and we show the three
  highest of them for scale; the four unstarred rows are all the unstarred agent entries. The Generalization
  values of Mibot-RUA and the baseline are the means of their standard and randomised halves. Our v4.2 and v1.0 rows do not conform and were never on the board.}
  \label{tab:main}
\end{table}

\Cref{tab:main} shows the result. In the committee's evaluation \sys{} scores 43.48 on the four scored
dimensions, with a success rate of 29.2\% (the mean of the four dimensions' success rates). On the day the result was listed
it carried no star and was third of the four agent entries without one: the two above it score 85.9 and 74.8, and
the official baseline scores 27.6. Our self-test of the same code on seed~0 gave 40.97 (success rate 26.8\%). The two runs
differ in seed and environment, and they agree: per task the official score is $2.1\pm3.7$ points higher, and
the dimension scores differ by 0.2 to 3.9 points. Six tasks differ by more than ten points, most of all
pour\_balls\_into\_vase (64 official, 16 in the self-test); the per-task difference has a standard deviation
of 10.9 points, where sampling alone would give about 6. Per-task scores are in \cref{fig:tasks} and
\cref{app:pertask}.

\paragraph{What the scores consist of.} Memory is the strongest dimension (73.0), carried by
match\_and\_pick\_from\_conveyor, swap\_blocks and cover\_blocks at 90 or above. Eleven tasks score 60 or
more. Four tasks score zero (push\_T, play\_Xylophone, plug\_in\_charger, make\_kong), and on eleven tasks no
episode succeeds. Much of the score is partial credit: on Long-Horizon tasks the success rate is 10.8\% and
the score 41.2, so most episodes reach some sub-goals and do not finish.

\paragraph{Standard and randomised configurations.} Each Generalization task is evaluated in a standard and a
\texttt{\_random} configuration. In the official run \sys{} scores 34.3 on the standard and 28.8 on the
randomised halves (success rates 27.7\% and 22.3\%). The paired difference over the 12 tasks is $-5.5\pm7.4$,
within noise; in the self-test it is $-3.8\pm4.2$. The agent has no component that could fit the standard
layouts, so a small gap is what we expect.

\subsection{What the review removed}\label{sec:exp-review}

v1.0 and v1.3 were both run on seed~0 with 50 episodes per task, by us, with the same model. Between them lie
three sets of changes, made in this order and without any run on the benchmark in between.
\begin{itemize}
  \item \emph{The step limit} (v1.1). v1.0 showed the model the steps taken and the limit after every cell,
        told it that steps were its budget, refused to give up while more than a quarter of the limit was
        left, and stopped a move at the limit. All of this is gone.
  \item \emph{What came from layout rollouts} (v1.2). A hold check that compared wrist-camera views before the
        close and after the lift; shorter hops while carrying; extra steps to settle a move; \texttt{park},
        \texttt{reach\_options}, \texttt{plan\_grip} and \texttt{turn\_held}; a wrist that \texttt{move\_to}
        adjusted by itself; the notes and hints attached to replies and refusals; and about 1{,}400 words of
        manipulation advice in the operating notes. Device constants that had been measured or fitted in
        simulation runs were replaced by values computed from the benchmark's files.
  \item \emph{Re-measured motion constants} (v1.3, \cref{tab:calibration}).
\end{itemize}

\begin{table}[!tbp]
  \centering\small
  \begin{tabular}{lcccc}
    \toprule
    Tasks & $n$ & v1.0 & v1.3 & $\Delta$ ($\pm2$\,SE over tasks) \\
    \midrule
    Generalization & 12 & 49.6 & 31.7 & $-17.9\pm13.9$ \\
    Precision      & 8  & 49.5 & 24.3 & $-25.2\pm21.7$ \\
    Long-Horizon   & 8  & 63.6 & 38.5 & $-25.1\pm16.9$ \\
    Memory         & 6  & 90.4 & 69.3 & $-21.1\pm17.6$ \\
    \midrule
    all scored     & 34 & 60.1 & 38.2 & $-21.9\pm8.4$ \\
    \bottomrule
  \end{tabular}
  \caption{v1.0 against v1.3 on seed~0 with 50 episodes per task, paired per task (task means; the
  dimension-weighted Agent score falls from 63.29 to 40.97).}
  \label{tab:review}
\end{table}

The Agent score falls by 22.3 points (\cref{tab:review}). The loss is spread over all four dimensions and
over 19 of the 34 tasks (by more than 9 points, twice the per-task noise at 50 episodes); two tasks gain as
much, make\_toast ($+18$) and deposit\_coin ($+13$). The largest losses are play\_Xylophone ($-82$),
sweep\_blocks ($-68$), put\_bottles\_into\_dustbin ($-59$), play\_stacking\_toy ($-57$), push\_T and swap\_T
($-50$ each) and imitate\_sorting\_sequence ($-44$). Several of these went from nearly solved to zero
(\cref{fig:tasks}). The tasks that once had per-task knowledge lose more ($-33.2\pm14.6$ over 12 tasks) than
the others ($-15.7\pm9.4$ over 22): the general tools and advice had done most on the tasks that need a
specific procedure.

This comparison measures the three sets of changes together, and we cannot separate them. No intermediate
version was run on the benchmark, by design: choosing among them from such runs would itself have been tuning
from rollouts. We also do not have the traces of the v1.3 self-test at hand, so we do not analyse how its
episodes end. Two readings are open and probably both hold. Without the step count the model cannot pace
itself or decide when to stop refining, and without the advice and the hold check it learns within each
episode what v1.0 was told at its start.

Two details of the v1.0 run: all its units ran internal version 4.3.1 except the last 34 of play\_Xylophone's
50 episodes, which ran 4.3.2 after that unit was interrupted (4.3.2 only adds the 600\,s limit on a cell's
computing time). In every run of ours, units interrupted by infrastructure were resumed from RoboDojo's
per-episode manifest, and no unit was rerun for its score.

\subsection{What task knowledge was worth}\label{sec:exp-conf}

\begin{figure}[!tbp]
  \centering
  \includegraphics[width=\linewidth]{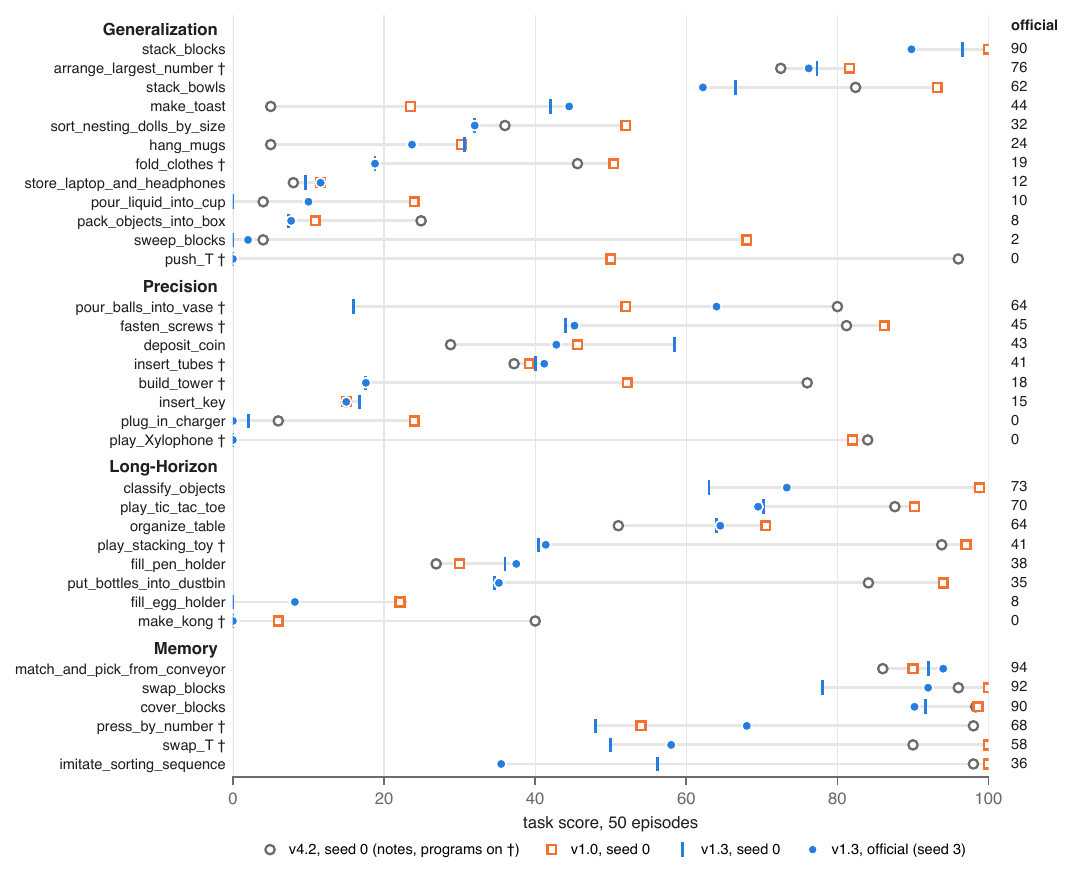}
  \caption{Per-task scores of v4.2, v1.0 and v1.3 on seed~0 and of v1.3 in the official evaluation (seed~3),
  all with 50 episodes per task; the number at the right is the official score. $\dagger$ marks the 12 tasks
  for which v4.2 had per-task notes or a program. The two v1.3 runs lie close together on most tasks; v1.0
  (squares) lies far to the right of them on about half.}
  \label{fig:tasks}
\end{figure}

Our earlier version v4.2 used the same runtime, plus benchmark rules read from the scoring code, per-task
notes on 11 tasks and per-task programs on 2, covering 12 distinct tasks. It was evaluated the same way, on
seed~0 with 50 episodes per task. \Cref{fig:tasks,tab:conf} pair it with v1.0 task by task. The
comparison is confounded: v4.2 used \texttt{gpt-6.1-sol}, there were general changes in between, and v1.0
adds the official description. Still, the split is clear. On the 12 tasks that had task knowledge, the
version without it loses $12.0\pm12.4$ points per task. The largest losses are push\_T ($-46$),
press\_by\_number ($-44$), make\_kong ($-34$), pour\_balls\_into\_vase ($-28$) and build\_tower ($-24$), all
tasks whose notes or programs encoded a procedure. On the other 22 tasks it gains $10.2\pm6.5$, which
reflects the stronger model, the description and general fixes. At 50 episodes per task the per-task noise is
about 4.5 points (\cref{fig:noise}), so the large differences are not noise.

\begin{table}[!tbp]
  \centering\small
  \begin{tabular}{lcccc}
    \toprule
    Tasks & $n$ & v4.2 (notes, programs) & v1.0 & $\Delta$ ($\pm2$\,SE over tasks) \\
    \midrule
    with task knowledge in v4.2 & 12 & 74.5 & 62.5 & $-12.0\pm12.4$ \\
    without                     & 22 & 48.5 & 58.7 & $+10.2\pm6.5$ \\
    all scored                  & 34 & 57.7 & 60.1 & $+2.4\pm7.0$ \\
    \bottomrule
  \end{tabular}
  \caption{v4.2 against v1.0 on seed~0 with 50 episodes per task, paired per task (task means, not dimension-weighted).}
  \label{tab:conf}
\end{table}

An earlier ablation inside one version points the same way. With the same model (\texttt{gpt-6.1-sol}),
switching notes and programs off and the official description on scored 50.9 on seed~0 at four episodes per
unit, against 62.2 for v4.2 at 50 episodes: about 11 points on the Agent score. The Memory dimension lost
only 4.8, because the official descriptions carry most of what its notes had said. Adding more text did not
help either: the unofficial task wiki cost $-8.2\pm7.2$ per unit over 52 pairs in an earlier harness
(\cref{fig:forest}).

\subsection{Skills we built and withdrew}\label{sec:exp-withdrawn}

\begin{figure}[!tbp]
  \centering
  \includegraphics[width=\linewidth]{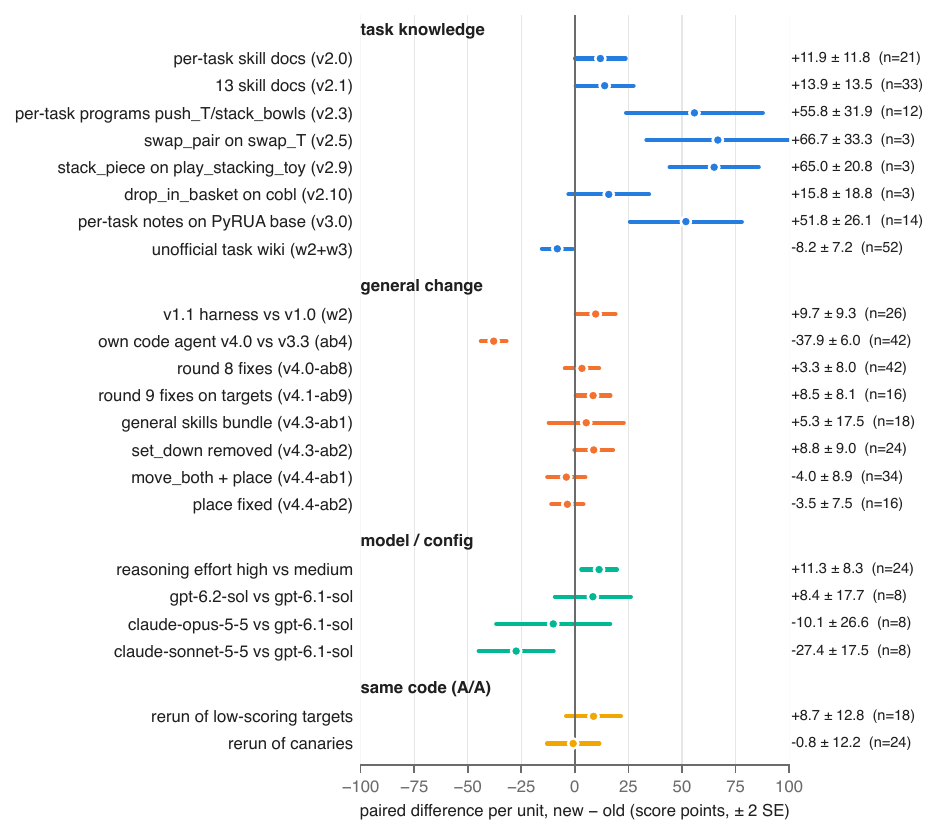}
  \caption{Paired A/B experiments from our development ledger: per-unit difference new $-$ old, $\pm2$\,SE
  (ledger values given at 1\,SE are doubled). All of these experiments ran on the benchmark's layouts, before the review. \emph{Task knowledge} rows are shown for
  scale: apart from the unofficial wiki, each added 12 to 67 points on its units. Among \emph{general
  changes}, only the first version of our own runtime moved scores by more than 10 points, and downwards; the
  later ones stay within or near their intervals. The \emph{same-code (A/A)} rows show what regression to the
  mean alone produces on units selected for low scores. Data: \texttt{paper/data/ab\_experiments.csv}.}
  \label{fig:forest}
\end{figure}

Between the first version without per-task material and v1.0 we built a library of skills that look general:
\begin{itemize}
  \item planar \texttt{slide}/\texttt{fit\_outline}, which registers a flat object from head-camera silhouettes
        and slides it without lifting;
  \item \texttt{pour}, with every pose derived from the episode's own measurements;
  \item \texttt{insert}, \texttt{touch}, \texttt{grip\_side}, \texttt{measure\_upright} and \texttt{set\_down}.
\end{itemize}
Several measured well in paired A/Bs (\cref{fig:forest}). The planar skills solved push\_T, push\_T\_random
and swap\_T in 12 of 12 episodes, against 5 of 12. The pour, once its geometry was fixed, took the pouring units
from 0 to 37.5 on average.

Each of these skills, however, was first written while working on one or two evaluation tasks and generalised
afterwards. Rule~(iv) excludes ``a single-task workflow wrapped as a skill'', and we could not show that the
generalisation removed the task knowledge. We therefore withdrew all of them, together with their operating
notes and card constants. Neither v1.0 nor v1.3 contains any of them.

The withdrawal cost less than we expected. push\_T scored 50 in the v1.0 run, where the version with
\texttt{slide} had scored 100 at four episodes per unit, but swap\_T stayed at 100 and
pour\_liquid\_into\_cup reached 24 without \texttt{pour}. This is not a controlled measurement: the model also
changed between the two, and we did not run the withdrawn skills on and off side by side with the later
model. We read it as an indication, not more, that the general API with a stronger model recovers much of
what the single-task-derived skills provided. That general API was itself still tuned from rollouts
(\cref{sec:exp-review}).

\FloatBarrier
\subsection{Negative results}\label{sec:exp-negative}
\texttt{set\_down} lowered a held object until contact and only then let go. It failed in a characteristic way:
an object gripped low reaches the table before the fingers can be blocked, so the skill reported ``no contact''
and kept holding. This happened in 12 of 12 cases on cover\_blocks and 24 of 36 on build\_tower. Removing it
gained $8.8\pm9.0$ per unit on 24 placing units.

\texttt{move\_both} let both arms move in the same control steps, and \texttt{place} let go at the grasp
height. Both were meant to save steps. Two rounds measured $-4.0\pm8.9$ and $-3.5\pm7.5$ per unit, and steps
per episode did not change (659 vs.\ 666 in the first round, 739 vs.\ 727 in the second). The traces suggest
why. The model used the new calls (6.0 \texttt{move\_both} and 5.2 \texttt{place} per episode), but an episode
that is not finished spends whatever it saves on further attempts, so the step count stays at the budget;
only a change that makes attempts succeed more often shows up in the score. \texttt{place} did the opposite on
some tasks: it refused to let go in cases its height test did not cover, and the model then spent steps
working around it. A text hint asking the model to locate flat objects from the head camera without moving a
wrist camera left its behaviour unchanged. The three changes were measured together, so we cannot attribute
the result to one of them.

\subsection{Base models}\label{sec:exp-models}

\begin{table}[!tbp]
  \begin{minipage}[c]{0.58\linewidth}
  \centering\small
  \begin{tabular}{@{}lccc@{}}
    \toprule
    Model & Mean & $\Delta$ vs.\ \texttt{gpt-6.1-sol} & \$ / ep. \\
    \midrule
    \texttt{gpt-6.1-sol}       & 57.8 & --              & 0.27 \\
    \texttt{gpt-6.2-sol}       & 66.2 & $+8.4\pm17.7$   & 0.79 \\
    \texttt{claude-opus-5-5}   & 47.7 & $-10.1\pm26.6$  & 2.72 \\
    \texttt{claude-sonnet-5-5} & 30.4 & $-27.4\pm17.5$  & 1.74 \\
    \bottomrule
  \end{tabular}
  \end{minipage}\hfill
  \begin{minipage}[c]{0.4\linewidth}
  \centering
  \includegraphics[width=\linewidth]{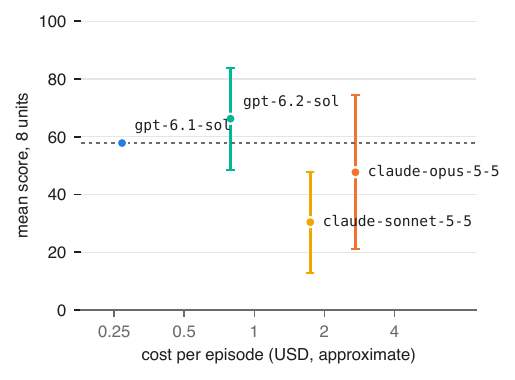}
  \end{minipage}
  \caption{Base models on the same code: reasoning effort high, seed~0, eight units (two per scored
  dimension) at four episodes each, all arms concurrent; differences are paired over units, $\pm2$\,SE. Claude
  models were called through the Messages API with adaptive thinking; eight of their episodes lost to gateway
  errors are excluded. Costs per episode are approximate figures from our ledger and were not recomputed from
  these traces.}
  \label{tab:models}
\end{table}

\Cref{tab:models} compares base models on the code of v1.0. \texttt{gpt-6.2-sol} at reasoning effort high is the
configuration the team designated for the submission, and v1.3 keeps it. The comparison is a small one that
accompanied that decision; its intervals are too wide to have decided it. Its $+8.4$ is within noise at about three times the cost of \texttt{gpt-6.1-sol}.
\texttt{claude-opus-5-5} was not better overall, but it solved fold\_clothes in 3 of 4 episodes where
\texttt{gpt-6.1-sol} solved none. Its traces show a different strategy: it located the flat cloth from the
head camera alone and moved both arms together, instead of spending steps on wrist-camera views.
With eight units per arm the intervals are wide. Only the gap to \texttt{claude-sonnet-5-5} is clearly
outside them.

Reasoning effort mattered more than the model version. On v4.2, effort high scored $11.3\pm8.3$ points per
unit above effort medium over 24 units (\cref{fig:forest}). Because thinking costs no steps under the step
bridge, the only price of a higher effort is money and wall-clock time.

\subsection{Where version 1.0 failed}\label{sec:exp-failures}
This analysis is of the v1.0 run on seed~0, the last run for which we hold every episode's trace. v1.0 knew its
step budget; v1.3 does not.

\begin{table}[!tbp]
  \centering\small
  \begin{tabular}{lrrrrrrr}
    \toprule
    Dimension & Episodes & Success & Budget & Early end & Give up & Agent stop & Partial credit \\
             &          & \%      & \%     & \%        & \%      & \%         & \% of failures \\
    \midrule
    Generalization & 600 & 43.5 & 53.7 & 0.2 & 2.2 & 0.5 & 45 \\
Precision & 400 & 42.2 & 57.2 & 0.0 & 0.2 & 0.2 & 59 \\
Long-Horizon & 400 & 49.0 & 50.5 & 0.0 & 0.2 & 0.2 & 74 \\
Memory & 300 & 90.3 & 3.0 & 6.0 & 0.0 & 0.7 & 3 \\
\midrule
All & 1700 & 52.8 & 44.8 & 1.1 & 0.9 & 0.4 & 55 \\
\bottomrule

  \end{tabular}
  \caption{How the 1{,}700 episodes of the v1.0 run ended. \emph{Budget}: the step budget ran out (at least
  90\% used by the agent's count, which trails the simulator by the last motion). \emph{Early end}: the
  benchmark ended the episode earlier, e.g.\ after a violated constraint. \emph{Agent stop}: the agent loop
  stopped (model time or reminders used up).}
  \label{tab:endings}
\end{table}

\begin{figure}[!tbp]
  \centering
  \includegraphics[width=\linewidth]{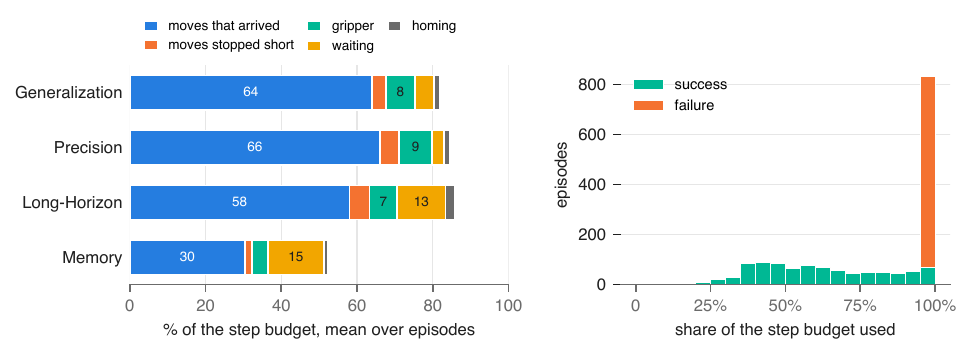}
  \caption{Step budget in the v1.0 run. Left: share of the budget an average episode spends, by what the
  steps were. ``Moves stopped short'' are moves that something blocked before the target. Right: share of the
  budget used per episode. Successful episodes end wherever they succeed; failed episodes pile up at 100\%.}
  \label{fig:budget}
\end{figure}

\begin{figure}[!tbp]
  \centering
  \includegraphics[width=\linewidth]{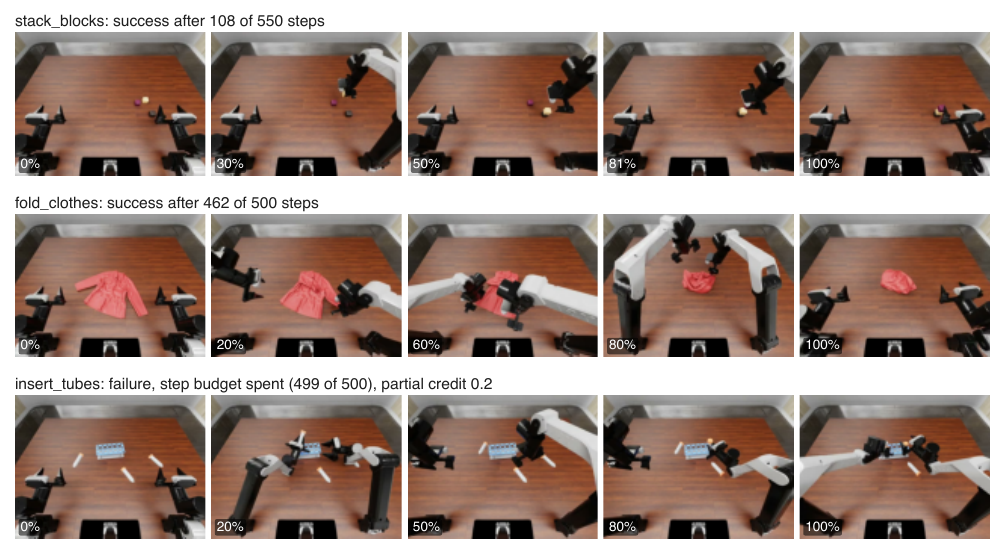}
  \caption{Head-camera frames from three episodes of the v1.0 run, with the share of the
  episode elapsed. Top: a stack solved by one arm
  in a fifth of the step budget (its code is in \cref{fig:trace}). Middle: a bimanual fold that needs nearly all
  of the budget. Bottom: a typical failure, an insertion task that still has tubes on the table when the budget
  runs out and ends with partial credit.}
  \label{fig:qual}
\end{figure}

v1.0 almost never failed by giving up or crashing (\cref{tab:endings}). Of the failed episodes, 95\% end
on the step budget, after using on average 97\% of it (\cref{fig:budget}, right); successful episodes use
62\%. More than half of the failures still collect partial credit, and on Long-Horizon tasks three quarters
do. These are episodes that were making progress and ran out of steps (\cref{fig:qual}, bottom). Memory is different: 90\% of its
episodes succeed, and most of its failures are early ends, all on press\_by\_number (18 episodes) when a
button was pressed once too often.

\paragraph{Where the steps go.} Of the steps spent, 73\% are arm motion that reached its
target (\cref{fig:budget}, left). Blocked moves, gripper actions and homing are small, and waiting matters
only on Memory and Long-Horizon tasks that have something to wait for. The budget is therefore not lost to
failed motion: 95\% of moves arrive (\cref{tab:process}). It is spent on motion that does not advance the task.
The development traces of the placing tasks (pack\_objects\_into\_box, build\_tower, insert\_tubes) show what
that motion is:
\begin{itemize}
  \item 35--45\% of steps are in cells that never command a gripper: moves made to look, mostly to bring a
        wrist camera above an object;
  \item the far half of the table is out of reach for a vertical wrist more than 10\,cm above it, so the
        model tilts the wrist or moves the whole work site closer;
  \item turning a held object is expensive: one insert\_tubes episode spent 400 of its 500 steps on the
        first tube.
\end{itemize}

\begin{table}[!tbp]
  \centering\small\setlength{\tabcolsep}{4pt}
  \begin{tabular}{@{}lrrrrrrrr@{}}
    \toprule
     & Cells & Steps & Budget & Moves & Stopped & Input & Output & Time \\
     &       &       & used \% &      & short \% & tok.\ (M) & tok.\ (k) & (min) \\
    \midrule
    v4.2 (\texttt{gpt-6.1-sol}) & 29 & 614 & 76 & 53 & 4.9 & 0.53 & 9.4 & 10.6 \\
v1.0 (\texttt{gpt-6.2-sol}) & 47 & 655 & 78 & 71 & 5.2 & 1.34 & 16.7 & 13.7 \\
\midrule
\quad Generalization & 59 & 708 & 82 & 82 & 5.0 & 1.96 & 20.5 & 17.3 \\
\quad Precision & 45 & 595 & 85 & 78 & 3.9 & 1.07 & 18.3 & 11.0 \\
\quad Long-Horizon & 50 & 792 & 86 & 75 & 6.7 & 1.42 & 17.3 & 16.5 \\
\quad Memory & 21 & 444 & 52 & 33 & 5.9 & 0.33 & 6.2 & 6.4 \\
\bottomrule

  \end{tabular}
  \caption{Per-episode means on the 34 scored tasks, from the agents' traces. \emph{Moves}: executed
  fingertip moves; \emph{stopped short}: the share of them that something blocked. Input tokens are summed
  over an episode's requests, so re-sent context counts each time. v4.2's traces lack the record of each
  unit's last episode and of four resumed units; its row covers the rest.}
  \label{tab:process}
\end{table}

\paragraph{What the stronger configuration bought.} Compared with v4.2, v1.0 writes 60\% more cells per
episode and executes a third more moves within nearly the same number of steps (\cref{tab:process}): it works
in smaller, more often checked moves. It also reads two and a half times as many input tokens, most of them
re-sent context. A median episode takes 41 cells, 0.85\,M tokens and 10 minutes; the whole run took 2.3
billion tokens and 389 hours of episode time.

For v1.0, step efficiency was therefore the main lever left. Model time is free under the step bridge, so an
agent that plans more per look and moves both arms at once should score higher. Our general attempts at the
latter did not pay off (\cref{sec:exp-negative}), and under the rules as now read they could no longer be
developed against the benchmark.

\FloatBarrier
\section{Discussion and Limitations}\label{sec:discussion}

\paragraph{Official run and self-test.} The main number is the committee's, from its own run of the released
code on seed~3. Our self-test of the same code on seed~0 is 2.5 points lower. The two differ in seed and in
environment, and the difference is of the size the noise predicts: at 50 episodes per task the sampling error of
a task score is about 4.5 points and that of the four-dimension mean about 1 point, before any variation
between seeds. The numbers for v4.2 and v1.0 are our own runs only.

\paragraph{One seed each.} Each run covers one seed, as the Agent track asks. The 22-point difference between
v1.0 and v1.3 is far outside what seeds and sampling explain, and both were run on the same seed; the
2.5 points between our run and the committee's are not.

\paragraph{The two comparisons are not ablations.} \Cref{tab:conf} pairs two versions that differ in more
than task knowledge: the base model, the official description and general fixes. \Cref{tab:review} measures
the removal of the step limit, the removal of rollout-derived parts and the re-measured constants together.
In both, the direction and rough size are clear and the attribution to single items is not.

\paragraph{What the evaluated version cannot undo.} Removing what was tuned from rollouts does not make the
design independent of them. Code as actions, the remaining \robo{} calls, reachability checks before a move
and joint-space control on the policy side were all designed while we ran the benchmark, and choices among
designs were informed by what we saw there. The service safeguards were added after failures in our runs. We disclosed
these points to the committee with the submission.

\paragraph{Provenance is hard to audit.} The rule against single-task workflows wrapped as skills concerns
\emph{how} a skill came to be, which code alone does not show. We resolved this conservatively by withdrawing
every skill whose development history touched an evaluation task, and we publish that history. The same holds
one level up: whether a threshold or a sentence of advice came from rollouts is a fact about its history. We
had recorded that history for each constant, which is what let the review and the removal be specific.
A benchmark that wants general skills could provide development tasks that are disjoint from the evaluation
tasks.

\paragraph{Cost and access.} The v1.0 run used a commercial model through an API at roughly \$0.8 per
episode by our ledger. The traces of this version record total input and output tokens but not which input
tokens were served from the provider's cache, so we cannot recompute the cost exactly from them. Results
depend on model versions that may change or disappear, and on a gateway whose failures cost wall-clock time.

\paragraph{Small comparisons.} The base-model comparison has eight units per arm and several development A/Bs
have 16 to 34. Their intervals are wide, and we draw conclusions only where an effect is clearly outside
them.

\paragraph{Scope.} The work covers one simulator and one embodiment, and the Open dimension is not reported.
Remaining weaknesses are precise reorientation, insertion, pushing without lifting and finishing long tasks
within their steps.

\section{Release}\label{sec:release}
The agent is released as an XPolicyLab policy adapter at
\url{https://github.com/yaowu-ai/actbridge-robodojo-submission}. As the Agent Track Rules require, the
development and evaluation logs are published with it as a release archive:
\begin{itemize}
  \item the code of every release from v1.0 to v1.3, with review notes that list each removed item and where
        it had come from;
  \item the calibration scene, its protocol as written before the run, all 13{,}140 records and the analysis
        with the three amended rules;
  \item RoboDojo's summaries of the official evaluation and of our self-tests of v1.0 and v1.3;
  \item the complete record of the v1.0 run: RoboDojo's result file and the agent's trace for each of the
        1{,}700 episodes (every cell the model wrote, its output, every executed motion and every failed model
        request);
  \item an English edition of our version ledger from the first version of this runtime onward, with every
        measurement and decision, including the versions that used per-task knowledge and the changes that
        were rejected;
  \item the per-episode tables behind this paper and the scripts that produce its figures and tables from
        them.
\end{itemize}
Model names are given as used. Identifiers of our model gateway are redacted in the logs; nothing else is
edited. Raw traces of the development A/Bs, of v4.2 and of the v1.3 self-test are not part of the archive; their
per-unit and per-episode scores are.

\section{Conclusion}\label{sec:conclusion}
A code-as-action agent that receives nothing task-specific except the official description, and whose text,
tools and constants owe nothing to rollouts on the benchmark, scores 43.48 on RoboDojo's Agent board in the
committee's evaluation and 40.97 in our own run of the same code. That is well above the official baseline and
far below the best entries.

Getting there removed two layers of knowledge, and we could measure both on the same seed. Per-task notes
and programs were worth about 12 points on the 12 tasks that had them, and a stronger model with general
fixes made up for that elsewhere. The second layer was worth more: the step count shown to the model, the
skills, thresholds and advice refined in runs on the benchmark's layouts, and hand-set motion constants
together accounted for 22 points, spread over all dimensions. Such knowledge names no task and passes any
test of the text; only the record of where each item came from shows it.

Two findings point to what comes next. First, an agent that may not learn from the benchmark has to bring its
manipulation competence from elsewhere: from the model, from scenes of its own like our calibration scene, or
from development tasks that are disjoint from the evaluation tasks, which a benchmark could provide. Second,
progress on this benchmark is hard to see. One unit at four episodes has a standard deviation of 16 points, an
automated improvement loop that ignored this promoted nothing, and several of our own plausible changes
measured negative. We hope that the released code, logs and scripts help others build on these results.

\bibliographystyle{plainnat}
\bibliography{refs}

\appendix
\section{Per-task scores}\label{app:pertask}
Task scores with 50 episodes per task, as reported by RoboDojo's \texttt{summarize}. v4.2, v1.0 and the first
v1.3 column are our runs on seed~0; the official columns are the committee's run of v1.3 on seed~3. For
Generalization tasks the 50 episodes are 25 of the standard and 25 of the \texttt{\_random} configuration; the
last two columns give the official score on each. $^\dagger$: v4.2 had per-task notes or a program for this task.
\begin{center}\small
\begin{longtable}{lrrrrrrr}
\toprule
 & v4.2 & v1.0 & v1.3 & \multicolumn{4}{c}{v1.3, official (seed 3)} \\ \cmidrule(l){5-8}
Task & seed 0 & seed 0 & seed 0 & score & success \% & standard & random \\ \midrule\endhead
\multicolumn{8}{l}{\emph{Generalization}} \\
\quad arrange\_largest\_number$^\dagger$ & 72.5 & 81.6 & 77.3 & 76.2 & 68 & 82.6 & 69.8 \\
\quad fold\_clothes$^\dagger$ & 45.6 & 50.4 & 18.8 & 18.8 & 0 & 18.4 & 19.2 \\
\quad hang\_mugs & 5.0 & 30.2 & 30.6 & 23.7 & 8 & 23.2 & 24.2 \\
\quad make\_toast & 5.0 & 23.5 & 42.0 & 44.5 & 32 & 56.0 & 33.0 \\
\quad pack\_objects\_into\_box & 24.9 & 10.9 & 7.4 & 7.7 & 0 & 6.8 & 8.6 \\
\quad pour\_liquid\_into\_cup & 4.0 & 24.0 & 0.0 & 10.0 & 10 & 0.0 & 20.0 \\
\quad push\_T$^\dagger$ & 96.0 & 50.0 & 0.0 & 0.0 & 0 & 0.0 & 0.0 \\
\quad sort\_nesting\_dolls\_by\_size & 36.0 & 52.0 & 32.0 & 32.0 & 32 & 44.0 & 20.0 \\
\quad stack\_blocks & 100.0 & 100.0 & 96.6 & 89.8 & 88 & 89.8 & 89.8 \\
\quad stack\_bowls & 82.4 & 93.2 & 66.5 & 62.2 & 58 & 72.8 & 51.6 \\
\quad store\_laptop\_and\_headphones & 8.0 & 11.6 & 9.6 & 11.6 & 2 & 13.6 & 9.6 \\
\quad sweep\_blocks & 4.0 & 68.0 & 0.0 & 2.0 & 2 & 4.0 & 0.0 \\
\addlinespace
\multicolumn{8}{l}{\emph{Precision}} \\
\quad build\_tower$^\dagger$ & 76.0 & 52.2 & 17.6 & 17.6 & 0 & &  \\
\quad deposit\_coin & 28.8 & 45.6 & 58.4 & 42.8 & 30 & &  \\
\quad fasten\_screws$^\dagger$ & 81.2 & 86.2 & 44.0 & 45.2 & 18 & &  \\
\quad insert\_key & 15.0 & 15.0 & 16.7 & 15.0 & 0 & &  \\
\quad insert\_tubes$^\dagger$ & 37.2 & 39.2 & 40.0 & 41.2 & 6 & &  \\
\quad play\_Xylophone$^\dagger$ & 84.0 & 82.0 & 0.0 & 0.0 & 0 & &  \\
\quad plug\_in\_charger & 6.0 & 24.0 & 2.0 & 0.0 & 0 & &  \\
\quad pour\_balls\_into\_vase$^\dagger$ & 80.0 & 52.0 & 16.0 & 64.0 & 64 & &  \\
\addlinespace
\multicolumn{8}{l}{\emph{Long-Horizon}} \\
\quad classify\_objects & 98.8 & 98.8 & 63.0 & 73.3 & 58 & &  \\
\quad fill\_egg\_holder & 22.2 & 22.1 & 0.0 & 8.2 & 0 & &  \\
\quad fill\_pen\_holder & 26.9 & 30.0 & 36.0 & 37.5 & 4 & &  \\
\quad make\_kong$^\dagger$ & 40.0 & 6.0 & 0.0 & 0.0 & 0 & &  \\
\quad organize\_table & 51.0 & 70.5 & 64.0 & 64.5 & 18 & &  \\
\quad play\_stacking\_toy$^\dagger$ & 93.8 & 97.0 & 40.4 & 41.4 & 0 & &  \\
\quad play\_tic\_tac\_toe & 87.6 & 90.2 & 70.2 & 69.5 & 2 & &  \\
\quad put\_bottles\_into\_dustbin & 84.1 & 94.0 & 34.6 & 35.2 & 4 & &  \\
\addlinespace
\multicolumn{8}{l}{\emph{Memory}} \\
\quad cover\_blocks & 98.3 & 98.6 & 91.6 & 90.2 & 86 & &  \\
\quad imitate\_sorting\_sequence & 98.0 & 100.0 & 56.2 & 35.5 & 0 & &  \\
\quad match\_and\_pick\_from\_conveyor & 86.0 & 90.0 & 92.0 & 94.0 & 94 & &  \\
\quad press\_by\_number$^\dagger$ & 98.0 & 54.0 & 48.0 & 68.0 & 68 & &  \\
\quad swap\_T$^\dagger$ & 90.0 & 100.0 & 50.0 & 58.0 & 58 & &  \\
\quad swap\_blocks & 96.0 & 100.0 & 78.0 & 92.0 & 92 & &  \\
\bottomrule
 
\end{longtable}
\end{center}

\section{Run configuration}\label{app:config}
Configuration of the evaluated version, v1.3.
\begin{center}\small
\begin{tabular}{@{}lp{0.62\linewidth}@{}}
\toprule
Model, reasoning effort & \texttt{gpt-6.2-sol}, high; one tool (\texttt{run\_python}) on the Responses API \\
Task-dependent input & the official Detail Description, read from the observation \\
Observations & three RGB cameras ($640\times480$) and joint states; no depth, no metadata \\
Actions & joint-space targets for both arms and grippers \\
Images kept in context & the latest three; older ones are replaced by a note \\
Model wall time per episode & 5{,}400\,s; afterwards the arms hold until the episode ends \\
Step limit & not given to the agent; the benchmark ends the episode \\
Motion constants & hop 0.01\,m and 20$^\circ$ per control step, tolerance 0.01\,m (\cref{tab:calibration}) \\
Longest wait per \texttt{get\_action} & 20\,s, then the reply is \texttt{wait} \\
Cell computing time & 600\,s without moving the device \\
Refused requests & after three in a row, old images and then history are dropped \\
Segmentation & SAM~3 as released, one local HTTP service per GPU (about 6.5\,GB) \\
Simulator & RoboDojo with Isaac Sim 5.1 (about 7.7\,GB), one unit per 24\,GB GPU; our v1.0 run used commit c3af1ac \\
Evaluation & official: seed 3, run by the committee; self-test: seed 0. 50 episodes per task (25+25 on Generalization); 34 tasks, 46 configurations \\
\bottomrule
\end{tabular}
\end{center}

\section{General operating notes}\label{app:prompt}
The text below is the operating document every episode receives, as released in v1.3. Names in braces are
filled in from the device card (arm mount positions, table height, image size, fingertip offset, hop length,
tolerance and the gripper reading that means ``holding''). The conformance test (\cref{sec:conformance}) asserts that the rendered
system text is identical for all tasks and that neither this document nor any \robo{} help text contains a
word from a list of task-traceable terms (object names, task names and checker vocabulary).
\begin{lstlisting}[basicstyle=\ttfamily\tiny]
# The device and the `robo` API

You control two 6-joint arms with parallel two-finger grippers over a table, by writing Python cells that call
`robo`. Each cell runs to its end before you see its output; motions inside a cell happen in order on the real
device and each returns what was measured afterwards. `robo.help("move_to")` prints a call's full description.

## Frames and units
- World frame in metres: x across the table (the left arm at x = {left_x}, the right arm at x = {right_x}),
  y away from the robot (both mounts at y = {mount_y}), z up. The table top is at z = {table_z}.
- Cameras: `cam_head` (fixed, looking down the table from behind the arms), `cam_left_wrist` and
  `cam_right_wrist` (on each wrist, looking along the fingers). Image pixels are (row, col), row 0 at the top,
  {width} x {height} pixels. In `cam_head` the left arm is on the left of the image.
- The grasp point of an arm is its fingertips, {fingertip} m beyond the wrist flange along the fingers. Every
  position you pass or get back is the grasp point.
- Wrist angles in degrees: `pitch` 0 points the fingers level and 90 straight down; `yaw` turns their heading
  about the vertical, 0 away from the robot and +90 toward the robot's left (-x); `roll` turns the fingers about
  their own axis. With the fingers straight down, `yaw` alone sets the line the fingers close along: yaw 0
  closes them along x, yaw 90 along y, and in between that line turns counter-clockwise seen from above (yaw
  and yaw + 180 are the same grasp). Within 5 degrees of straight down, readings give roll 0 and put the
  fingers' line in `yaw`. The start pose is pitch 0, yaw 0, roll 0.
- Gripper: 1 is open, 0 closed. `holding` is True when a gripper commanded closed reads above {miss}.

## Reading the scene
- `robo.task`: this episode's instruction.
- `robo.state()`: per arm `tip` [x, y, z], `pitch`, `yaw`, `roll`, `gripper` (reading), `gripper_command`,
  `holding`.
- `robo.show(*cameras)`: attach camera images to this cell's reply (default `cam_head`).
  `robo.show(camera, crop=(row0, col0, row1, col1))` attaches that part enlarged (up to {zoom:g}x); a pixel (r, c)
  of the enlarged part is (row0 + r / scale, col0 + c / scale) of the camera. Only the modules math, numpy and a
  few standard ones can be imported.
- `robo.image(camera, start=False, frame=None)`: the image as a numpy array [height, width, 3], for your own
  computation; `start=True` gives that camera's image from the episode's start.
- Looking back: a cam_head frame is kept after every move and every step of `robo.wait`, numbered in order
  from 0 (the start). `robo.history()` lists the kept frame numbers; `robo.show("cam_head", frame=k)` attaches
  frame k and `robo.image("cam_head", frame=k)` returns it.
- `robo.locate(prompt)` or `robo.locate(point=(row, col), camera="cam_head")`: segment a short noun phrase
  in the cameras, or the object under a pixel you found in that camera's image (then looked up in the other
  cameras by its rough position), and measure it: `center_xyz` (center of its top), `top_z`, `length_m` /
  `width_m` of its footprint, `yaw_deg` of its long side (from +x, counter-clockwise from above), `grasp_yaw`
  (the straight-down wrist yaw that closes the fingers across its short side; None for a round or square
  footprint), `method`, `views`, `score`. With two or more views (`method` "visual hull") the object's visual
  hull is measured; with one view ("one view") the height assumes a footprint as deep as wide. With `top_z=`
  the center is measured on that plane.
- `robo.segment(camera, prompt=... | point=(row, col))`: one camera's best mask: `score`, `pixels`,
  `centroid_rc`, `bbox_rc`; the mask (bool array) is in `robo.masks[camera]`.
- `robo.back_project(row, col, camera, z=None)`: the world point where that pixel's ray meets the horizontal
  plane at height `z` (default the table). `robo.project(point, camera)`: where a world point appears.
- `robo.triangulate((row, col), camera_a, (row, col), camera_b)`: the world point of one small spot
  pointed in two views, with `gap_m` (how far apart the two rays pass) and `angle_deg` (between the rays).
- `robo.camera_info(camera)`: intrinsics and camera-to-world pose (looks down its local -Z, +Y up).

## Moving
- `robo.move_to(arm, tip, pitch=None, yaw=None, roll=None, gripper=None)`: move the grasp point to `tip` with
  that wrist, then set the gripper if given (`robo.OPEN` = 1, `robo.CLOSE` = 0). An angle left out keeps its
  current value. The path is a straight line, interpolated (at most {hop} m and {turn} degrees per control
  step) and solved in joint space from the arm's current joints. A target the arm can't reach with that wrist
  raises an error before anything moves. The reply has the reached `tip`, `error_m`, the wrist angles reached,
  `gripper`, `holding`, and `ok`, which is False when the arm ended more than {tolerance} m from the target.
- The fingertips are never sent below {clearance} m above the table.
- `robo.can_reach(arm, tip, pitch=90, yaw=0, roll=0)`: True when `move_to` with that wrist would get there;
  nothing moves.
- `robo.set_gripper(arm, opening)`: open or close where the arm is; returns the reading and `holding`.
- `robo.home(arm="both")`: back to the start pose in joint space; the gripper opens unless its reading says it is
  closed on something (`open_gripper=True` opens it anyway).
- `robo.wait(steps)`: hold still for a few control steps.
- `robo.give_up()`: ends the episode as failed; only for a task that is impossible. A task that succeeds ends
  by itself.
\end{lstlisting}

\section{Infrastructure notes}\label{app:infra}
\paragraph{Driver 595.} Isaac Sim 5.1 crashed in its RTX scene database on every cloud host with NVIDIA driver
branch 595.x, after the application reported ready; hosts on 570 and 580 ran normally. On one day 13 of 19
newly created RTX~4090 hosts in our region had this driver. The driver reports
\texttt{maxMemoryAllocationSize} as $2^{64}-1$. A process-local Vulkan Profiles layer that overrides this one
property to 4292870144 lets the simulator run on the RTX~4090; we wrap each simulator process in it only
when the host driver is 595. Blackwell cards on 595 fail differently (an illegal instruction in a driver
library) and are not fixed by the layer, so we do not use them on that driver. Our pod-creation tool reads the
driver over SSH and discards hosts it cannot use.

\paragraph{Interruptions.} Cloud hosts rebooted under running batches, three or four at once on two
occasions, and the shared network volume once stalled for about 70 minutes, which froze every policy server
at the same minute. RoboDojo writes a manifest after every episode, and a relaunched unit continues from
it. A unit counts only with its full number of episodes, and aggregations drop units with fewer.

\paragraph{Benchmark fix.} Until upstream commit 09bd5f5, articulated parts whose layout requests it did not
return to their rest pose between episodes. On the evaluated layouts this affected the buttons of swap\_blocks
and press\_by\_number, which then scored zero whatever the policy did. Scores of these two tasks from before
and after the fix are not comparable, and no comparison in this paper mixes them.

\paragraph{Model gateway.} The gateway occasionally refused a request repeatedly (HTTP 400), returned rate
limits, or was unavailable for a provider for a period. The v1.0 run logged 7{,}808 model requests that still failed after the client's
retries; the agent loop then asks again while the arms hold still, which costs time but no steps. Episodes whose model never answered are excluded from development comparisons where stated.

\paragraph{Compute.} The v1.0 run took 389 hours of episode time on RTX~4090 pods with one unit per GPU
and used 2.3 billion model tokens, most of them re-sent input.

\end{document}